\documentclass[cameraready]{Interspeech}

\makeatletter
\def\ps@empty{\ps@fancy}
\makeatother

\title{Natural Speech Encodes Early Markers of Cognitive Decline: Evidence from Clinical Conversations}
\author[affiliation={1}, orcid=0009-0005-0160-6113, equalcontribution]{Yasaman}{Haghbin}
\author[affiliation={1}, orcid=0009-0009-1937-3396, equalcontribution]{Sina}{Rashidi}
\author[affiliation={1}, orcid=0009-0007-0668-5169]{Ali}{Zolnour}
\author[affiliation={2}, orcid=0000-0003-1045-0956]{	Margaret}{McDonald}
\author[affiliation={2}, orcid=0000-0003-4484-2990, correspondingauthor]{Maryam}{Zolnoori}

\address{
    $^1$ Independent Researcher \\
    $^2$ Columbia University, United States
}

\email{hbn.yasaman@gmail.com, sinarashidi46@gmail.com, 	zonour97@gmail.com, Margaret.McDonald@vnshealth.org, mz2825@cumc.columbia.edu}


\usepackage{comment}
\usepackage{graphicx}
\usepackage{subcaption}
\usepackage{caption}

\begin{document}

\maketitle

\begin{abstract}
Alzheimer's disease and related dementia (ADRD) remain largely undiagnosed, as early cognitive symptoms are rarely captured by structured clinical data. Natural speech offers a sensitive, non-invasive window into cognitive decline that structured clinical data cannot provide. This study validates conversational speech from phone calls and participant verbal communication as a biomarker for early cognitive impairment detection. Using an attention-based fusion model across 175 participants, structured clinical data alone achieved AUC = 0.74; adding phone calls improved performance (AUC = 0.76), and participant verbal communication yielded the largest gains (AUC = 0.90). The best configuration achieved AUC = 0.92 and F1 = 83.08, establishing naturalistic speech as a scalable, non-invasive biomarker in clinical settings.

\end{abstract}

\section{Introduction}
Alzheimer’s disease and related dementia (ADRD) represent a growing health burden \cite{alzassoc2013facts}, with 11–16 million projected cases by 2050 \cite{Petersen2016, uscensus2014aging}. Despite high healthcare costs, more than half of cases remain undiagnosed, often due to limited biomarkers and the subtlety of early symptoms \cite{Toth2018, nia_cognitive_assessment}. In response, the National Institute on Aging prioritizes AI–based screening methods for earlier detection.

Electronic Health Record (EHR) algorithms show limited success, as early cognitive signs are sparsely documented. Zolnoori et al. \cite{Zolnoori2023home} reported F1 = 63\% and AUC = 0.76 using Word2Vec on nursing notes plus structured data. Mao et al. \cite{Mao2023} fine-tuned BioClinicalBERT \cite{Grer2018} on notes from patients with prior MCI, achieving AUC of 0.88 and F1 = 68\%.

Recent studies \cite{Zolnoori2023, Zolnoori2025, Zolnoori2024} show that speech and language changes (e.g., phonetic errors, disfluencies, word-finding difficulties) are reliable markers of severe cognitive impairment, particularly Alzheimer’s disease. On public lab-recorded corpora such as DementiaBank and the ADReSSo-2021 Cookie Theft task \cite{Luz2021}, transformer-based and multimodal models achieve strong performance in separating Alzheimer’s cases, typically reflecting late-stage impairment, from controls \cite{Bang2024, Ying2022, Shao2026}. These datasets rely on brief, structured tasks that are resource-intensive and often miss the subtle signs of early decline present in natural conversation. While late-stage detection is easier, its clinical value is limited by the lack of effective treatments; the more impactful goal is early identification (e.g., MCI), where timely interventions may delay or partially reverse progression \cite{Liss2021}. Motivated by these limitations, we look beyond laboratory settings to real-world clinical care, a fast-growing U.S. sector delivering medical, rehabilitative, and supportive services \cite{OConnor2015}. Patient–nurse conversations offer a rich but underused source for cognitive impairment detection, with predictive value still unexplored. These interactions provide two complementary streams: an acoustic–prosodic channel (e.g., speech rate, pauses) reflecting subtle neurophysiologic change, and a linguistic channel (e.g., lexical content) often missing from EHRs. Together, they integrate content and delivery, offering a multimodal signal that complements structured EHR data and enhances cognitive decline detection. 

This study validates naturalistic conversational speech, drawn from check-in phone calls and patient–nurse communications in real-world care settings, as a biomarker for cognitive impairment detection. Rather than relying on controlled laboratory tasks, we leverage speech captured in ecologically valid, real-world care settings, where subtle cognitive signals manifest naturally in spontaneous communication. We hypothesize that naturalistic speech encodes clinically meaningful markers of cognitive decline that are not captured by structured EHR data alone, and that integrating these complementary modalities will substantially improve detection performance. To test this hypothesis, we develop an attention-based multimodal fusion framework to systematically quantify the incremental diagnostic value of each speech source (check-in phone calls and patient–nurse verbal communications) over EHR baselines.

\section{Method}
\begin{figure*}[t]
  \centering
  \includegraphics[width=\textwidth]{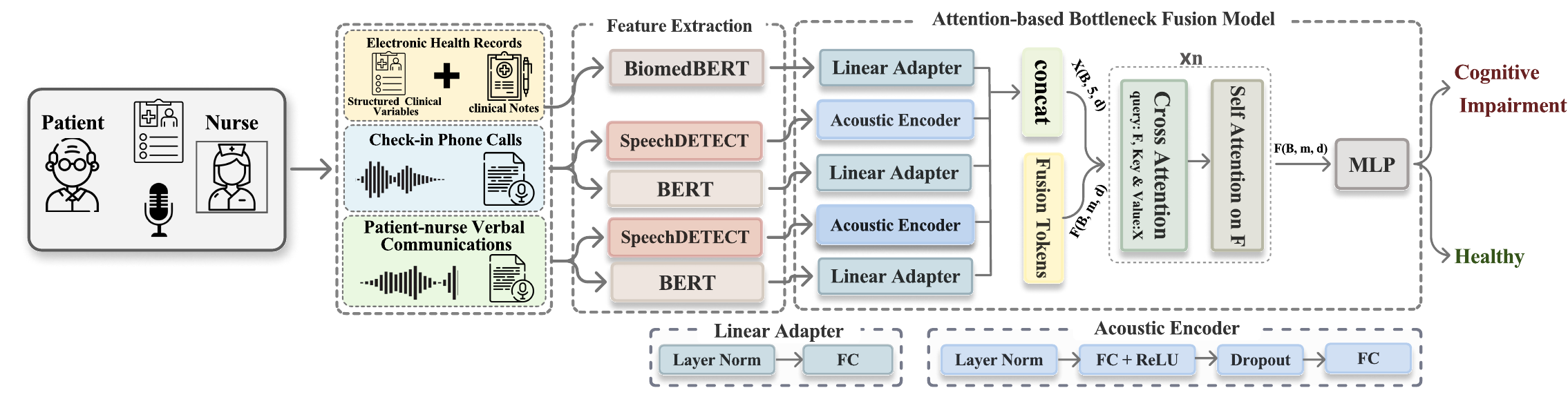}
  \caption{Multimodal cognitive impairment detection framework integrating EHR data with speech features from check-in phone calls and patient–nurse verbal communications via attention-based bottleneck fusion model}
  \label{fig:model}
\end{figure*}

As shown in Figure \ref{fig:model}, the framework integrates EHR data with speech data from check-in phone calls and patient–nurse verbal communications using a fusion model.

\subsection{Dataset}
The study’s dataset is a multimodal corpus of audio‑recorded patient–clinician interactions linked to EHR data. To the best of our knowledge, this represents the only dataset for cognitive impairment detection that utilizes both naturalistic patient-nurse verbal communication and check-in phone calls. \cite{Zolnoori2025}.

The study group comprised 175 individuals, including 47 with cognitive decline and 128 cognitively healthy. Demographically, 63.9\% were female, with ages ranging from 20 to 99 years (mean = 70.9, SD = 13.9). Age distributions were comparable across groups: in the cognitively healthy  group, 7.0\% were aged 29-50, 53.1\% aged 51-75, and 39.8\% aged 76-99; in the cognitive impairment group, 11.1\% were aged 29-50, 55.6\% aged 51-75, and 33.3\% aged 76-99.

The EHR data included two types of information. The first was structured clinical variables, consisting of approximately 100 features (e.g., “risk of fall,” “activities of daily living,” “age”). The second was free-text nursing notes, which captured narrative assessments of patient conditions, care-team communications, and administrative tasks.

The speech data comprised two sources: The first was check-in phone calls, conducted by research assistants using standardized questions such as “What changes have you noticed in your health over the past few days?” and “What symptoms have been bothering you lately?”. These calls averaged 9 minutes (SD = 5); all patients completed the first call, and 114 also completed a second. The second source was patient–nurse verbal communications, which included both clinical content (e.g., symptom review and functional status) and interactive dialogue (e.g., social exchanges, clarifications, storytelling) that reflected patients’ cognitive and communicative functioning in real-world care. These interactions were substantially longer, averaging 29 minutes (SD = 11), with 113 patients contributing one recording and 68 contributing two.

\subsection{Data preprocessing}
To prepare the EHR data, constant features were removed, and categorical variables were one-hot encoded for model compatibility. Free-text nursing notes that were empty or lacked meaningful clinical content were also excluded.

For speech data, preprocessing included transcription, speaker diarization, and imputation. Transcripts were generated with Amazon Web Services General Transcribe (AWS-GT) \cite{Song2023}. AWS-GT also provided word-level timestamps and diarization labels (e.g., Speaker 0 and Speaker 1). We used GPT-4o to map diarized speakers to patient or clinician roles, ensuring that cognitive decline detection relied only on patient speech. 

Finally, missing speech modalities were addressed using a mean imputation strategy. While no missing values were present in the EHR or first check-in call, some patients lacked either the second check-in call or patient-nurse verbal communications. To ensure the integrity of the evaluation, we calculated the mean value for each missing feature exclusively from the training set. These training-derived means were then used to fill missing values across the training, validation, and test sets.

\subsection{Feature extraction}
To capture acoustic and temporal signs of cognitive decline, we leveraged SpeechDETECT, a tool developed for speech analysis \cite{zolnoori2025national}. This system extracted features across six domains: (1) frequency, including fundamental frequency (F0) and formants (F1–F4); (2) spectral features and cepstral coefficients (e.g., MFCCs, spectral centroid); (3) voice quality metrics (e.g., noise-to-harmonic ratio, shimmer); (4) loudness and intensity (e.g., sound pressure level, short-time energy); (5) signal complexity (e.g., entropy, fractal dimension); and (6) fluency (e.g., pause rate, disfluencies, fillers, voice breaks), which are indicative of lexical retrieval difficulties and cognitive disorganization.

To capture linguistic patterns of cognitive decline, we used pre-trained transformer-based language models (e.g., BERT \cite{Devlin2018}, ClinicalBERT \cite{Huang2020}) to generate semantic and syntactic embeddings from speech transcripts and nursing notes. These models leverage self-attention mechanisms to capture contextual dependencies, word-level relationships, and sentence structure, enabling the detection of anomalies such as disfluencies and semantic errors that signal early impairment. Among the evaluated models, BERT performed best for speech transcripts and BioMedBERT \cite{Chakraborty2020} for nursing notes.

\subsection{Model architecture}

We implemented a lightweight attention-based fusion network, referred to as the bottleneck model, to integrate modalities. Structured EHR variables, linguistic embeddings (transcripts, nursing notes), and acoustic features (SpeechDETECT domains) were each projected into a common dimension $d$ with linear adapters (LayerNorm + FC) and acoustic encoders (LayerNorm + FC + ReLU + Dropout + FC), forming modality tokens. Concatenating these tokens produced $X=\left[T_1,A_1,T_2,A_2,E\right]\ \in\mathbb{R}^{5\times d}$.

To enable cross-modal integration, $m$ trainable fusion tokens $F^{\left(0\right)}\in\mathbb{R}^{m\times d}$  were introduced to act as an information bottleneck and compress information from all modalities. At each layer $\ell=1,\ldots,L$, cross-attention allowed $F$ to attend to modality tokens, followed by self-attention over $F$:

\begin{equation}
\begin{aligned}
\widetilde{F} &= \text{LN} \Bigl( F^{(\ell-1)} + \text{MHA}\bigl(F^{(\ell-1)}, X, X\bigr) \Bigr), \\[6pt]
F^{(\ell)} &= \text{LN} \Bigl( \widetilde{F} + \text{MHA}\bigl(\widetilde{F}, \widetilde{F}, \widetilde{F}\bigr) \Bigr)
\end{aligned}
\end{equation}

The final representation $H\ =\ LN(F^{\left(\ell\right)})$ was passed to a 2-layer MLP to produce the output logit. All attention blocks used pre-norm with residual connections and dropout, ensuring efficient training with limited parameters.
\begin{figure}[t]
    \centering

    \begin{subfigure}[t]{0.48\columnwidth}
        \centering
        \includegraphics[width=\linewidth]{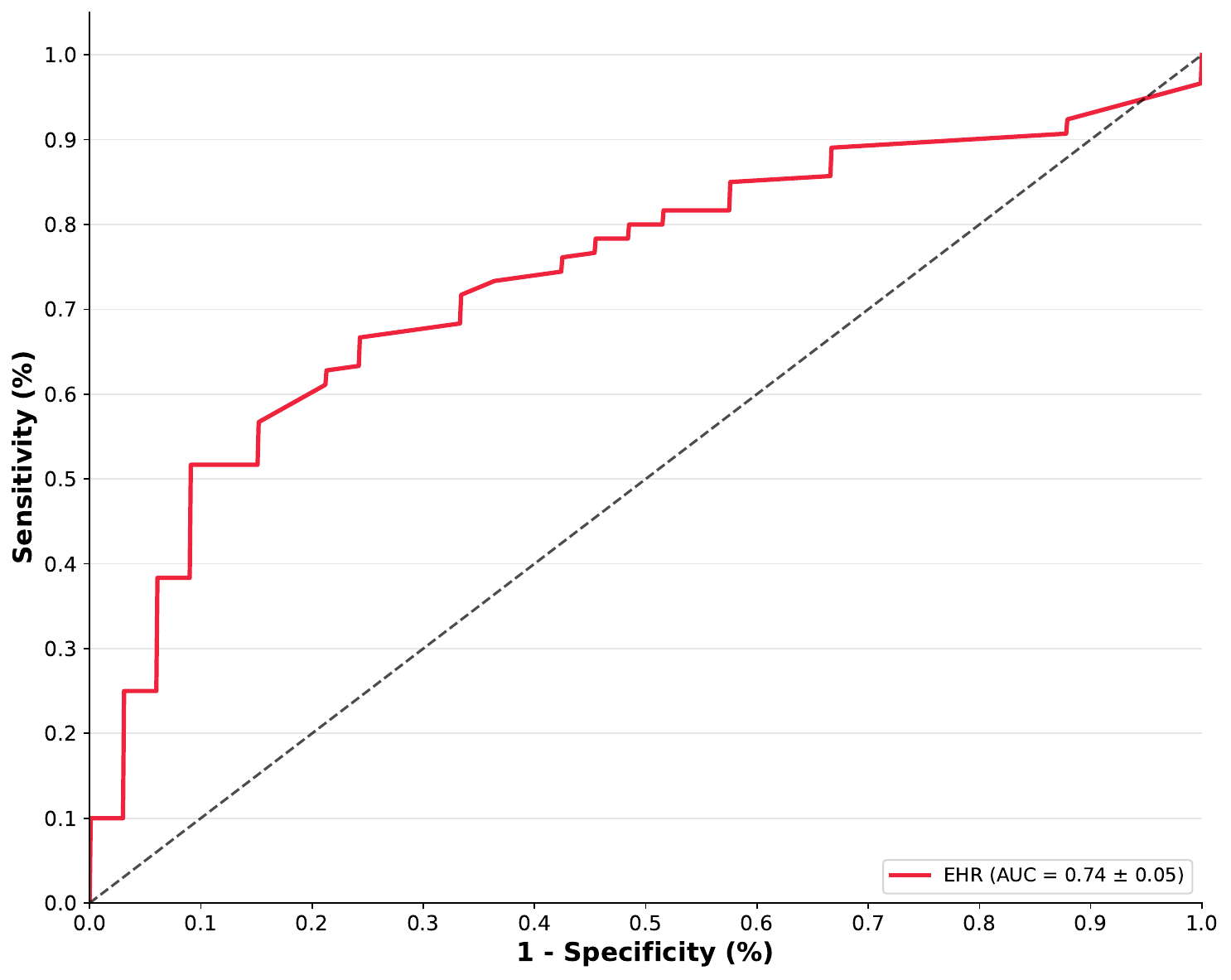}
        \caption{EHR Only}
        \label{fig:roc_a}
    \end{subfigure}\hfill
    \begin{subfigure}[t]{0.48\columnwidth}
        \centering
        \includegraphics[width=\linewidth]{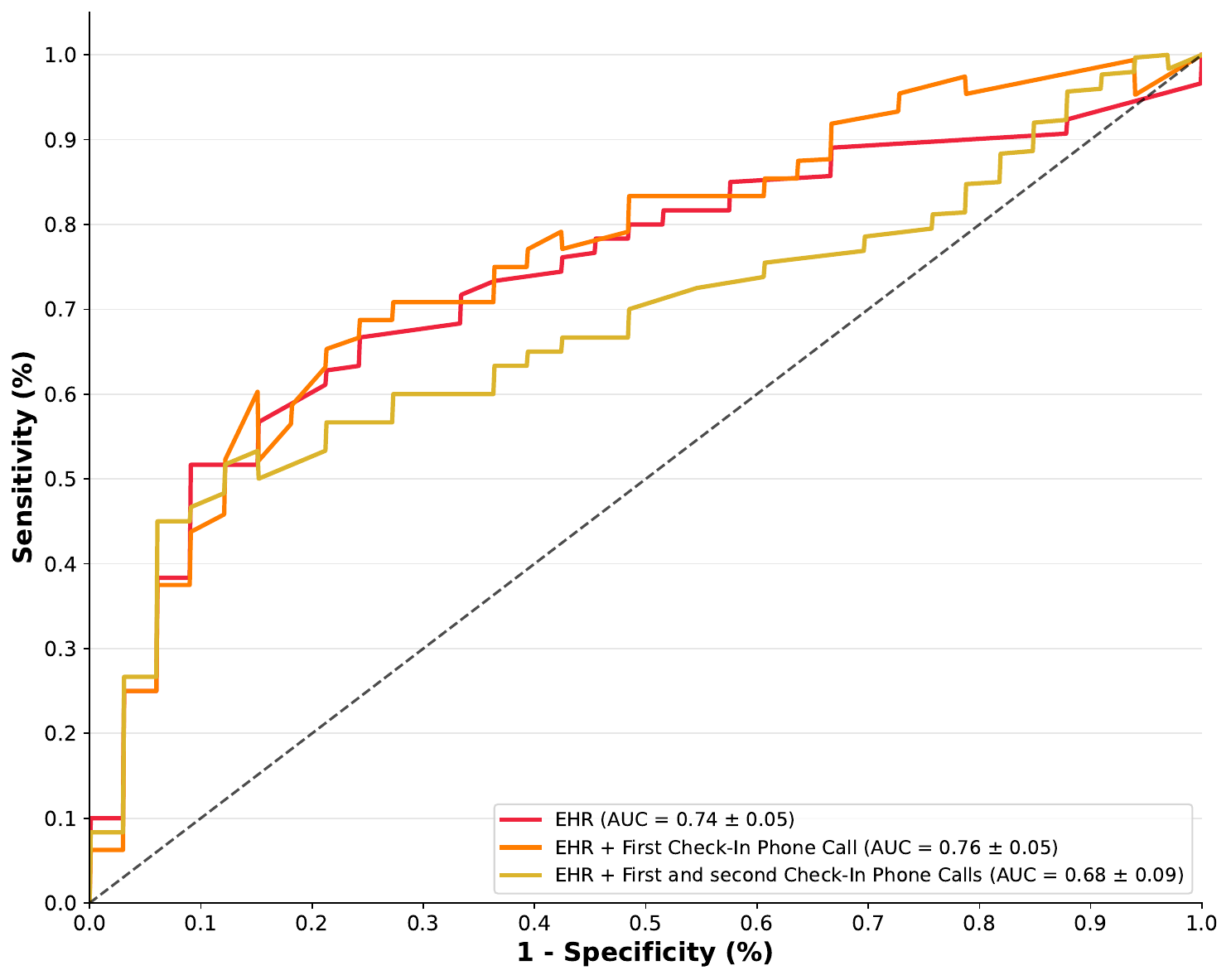}
        \caption{Check-In Phone Calls}
        \label{fig:roc_b}
    \end{subfigure}

    \vspace{0.6em}

    \begin{subfigure}[t]{0.48\columnwidth}
        \centering
        \includegraphics[width=\linewidth]{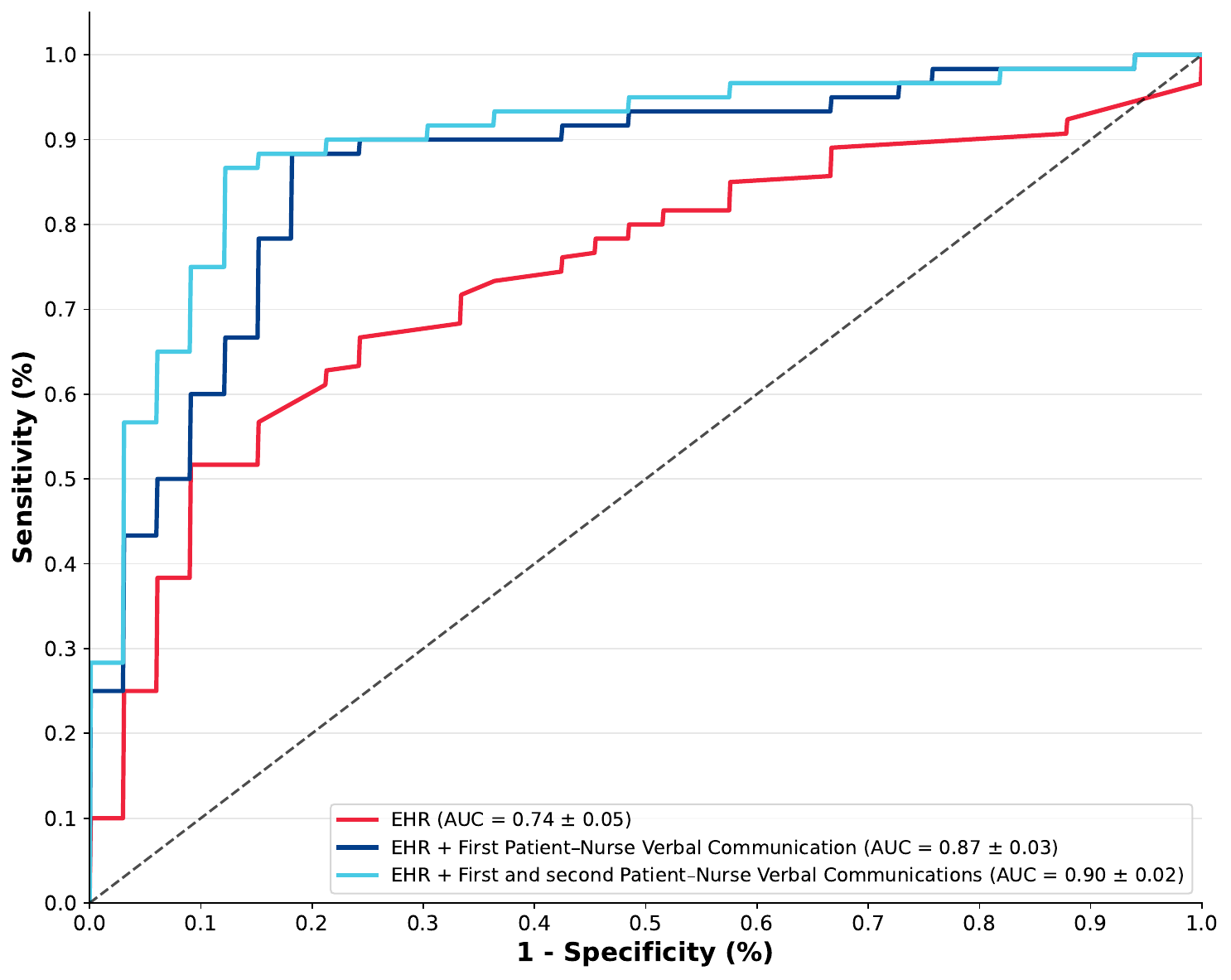}
        \caption{Patient-Nurse Verbal Communications}
        \label{fig:roc_c}
    \end{subfigure}\hfill
    \begin{subfigure}[t]{0.48\columnwidth}
        \centering
        \includegraphics[width=\linewidth]{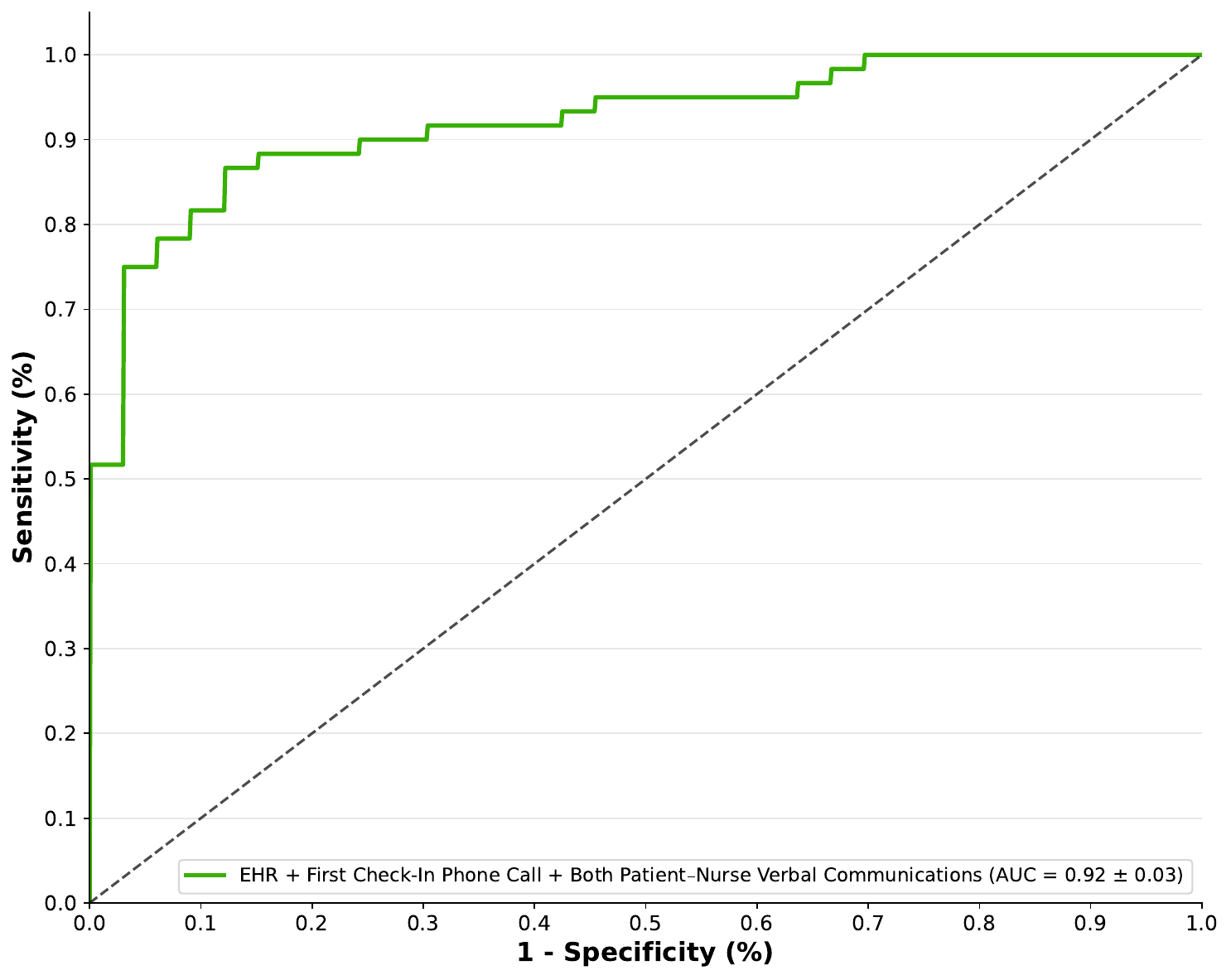}
        \caption{Best Model}
        \label{fig:roc_d}
    \end{subfigure}

    \caption{ROC curves for models predicting cognitive impairment: (a) EHR baseline (AUC = 0.74); (b) EHR + first check-in phone calls (AUC = 0.76); (c) EHR + both patient-nurse verbal communications (AUC = 0.90); and (d) best multimodal model with EHR + first check-in phone calls + both patient-nurse verbal communications (AUC = 0.92).}
    \label{fig:roc_curves}
\end{figure} 

\subsection{Model training and hyperparameter tuning}

The dataset was partitioned into training (55\%), validation (20\%), and test (25\%) sets, stratified by gender, cognitive outcome, and imputation status (observed vs. imputed) to maintain balanced splits.

The bottleneck fusion model was implemented with a streamlined architecture to focus attention on the most informative multimodal cues. The model utilized 8 attention heads and a single transformer layer. To act as the information bottleneck, we introduced 8 trainable fusion tokens ($m = 8$). The feed-forward network within each attention block employed a multiplier of 2. Training was conducted using class-weighted cross-entropy to address dataset imbalance, AdamW optimization, and early stopping based on the validation F1-score.

To systematically assess the incremental value of each modality, we adopted a stepwise training strategy: (1) baseline model with EHR data, (2) inclusion of check-in phone calls-derived acoustic and linguistic features, and (3) integration of patient-nurse verbal communication-derived speech and linguistic features. This approach isolated the added predictive value of each data source.

Finally, due to the inherent randomness in training, each configuration was run with five random seeds. We report the mean and standard deviation of the F1-score for cognitive impairment, macro F1-score, and AUC-ROC across runs.

\subsection{Modality weight contribution}
We applied the Gradient × Input attribution method \cite{pmlr-v70-shrikumar17a}, a first-order saliency technique, to quantify the relative contribution of each modality and feature group to cognitive decline predictions. For a multimodal input: 
\begin{equation}
x=\left(x_{EHR},{\ x}_{phone}^{ling},{\ x}_{phone}^{acoustic},\ldots,{\ x}_{patient-nurse}^{acoustic}\right)
\end{equation}
The model produced a scalar logit $f(x)$. For each input tensor $x_j\in R^{D_j}$, we computed a saliency score:
\begin{equation}    
S_{j\ }\ =\ ||\ x_{j\ }\odot\mathrm{\nabla}_{x_j}f(x)\ ||_1\ =\ \sum_{d=1}^{D}{|\ x_{j,d}.\frac{\partial f(x)}{\partial x_{j,d}}|}
\end{equation}
We then aggregated these scores at the modality level (e.g., $S_{phone}\ =\ {\ S}_{phone}^{ling}\ +{\ S}_{phone}^{acoustic}$) and normalized them so that contributions summed to one across modalities. Averaging over all samples yielded dataset-level modality attributions.

To further interpret model behavior, we applied the same procedure within modalities. Speech features from SpeechDETECT were grouped into acoustic domains (spectral/cepstral, voice quality, loudness/intensity, signal complexity, frequency, fluency), while structured EHR features were grouped into clinical categories (physiological, functional, demographics, behavioral, social determinants of health, psychological). Group-wise saliency percentages were averaged across the dataset, allowing us to identify which domains and categories carried the strongest predictive signals for cognitive decline.

\section{RESULTS}

\begin{table}[t]
\centering
\caption{Model Performance Across Modalities}
\begin{tabular}{lcc}
\hline
 & F1 (CI class) & Macro F1 \\
\hline
EHR Baseline & $58.22 \pm 3.18$ & $71.73 \pm 2.62$ \\
\hline
\multicolumn{3}{l}{\textit{Added values of check-in phone calls (CP)}} \\
EHR + First CP & $61.95 \pm 4.79$ & $72.52 \pm 4.85$ \\
EHR + Both CP & $59.20 \pm 5.90$ & $72.87 \pm 2.17$ \\
\hline
\multicolumn{3}{l}{\textit{Added values of patient-nurse verbal communications (VC)}} \\
EHR + First VC & $72.45 \pm 1.19$ & $80.12 \pm 0.95$ \\
EHR + Both VC & $78.22 \pm 2.12$ & $84.52 \pm 1.72$ \\
\hline
\textbf{Best Model} &  &  \\
EHR + First CP + Both VC & $83.08 \pm 3.59$ & $88.31 \pm 2.68$ \\
\hline
\end{tabular}
\label{Result_Table}
\end{table}

\subsection{Model performance}
The largest gains were observed with patient-nurse conversations. Adding the first patient-nurse verbal communication to the EHR baseline raised performance to AUC $= 0.87 \pm 0.03$ and F1 $= 72.45 \pm 1.19$, with further improvements when two conversations were included (AUC $= 0.90 \pm 0.02$; F1 $= 78.22 \pm 2.12$). See Table \ref{Result_Table} and Figure \ref{fig:roc_c} for more details.

The best configuration combined EHR, the first check-in phone call, and both patient-nurse verbal communications, achieving AUC $= 0.92 \pm 0.03$ (Figure \ref{fig:roc_d}) and balanced performance across metrics (F1 $= 83.08 \pm 3.59$; Macro F1 $= 88.31 \pm 2.68$). These findings underscore the complementary value of structured EHR data, check-in phone calls, and naturalistic patient-nurse interactions for early cognitive decline detection.

\subsection{Modalities contributions}\label{sec:contributions}

\begin{figure}[t]
    \centering
    \begin{subfigure}[t]{0.48\columnwidth}
        \centering
        \includegraphics[width=\linewidth]{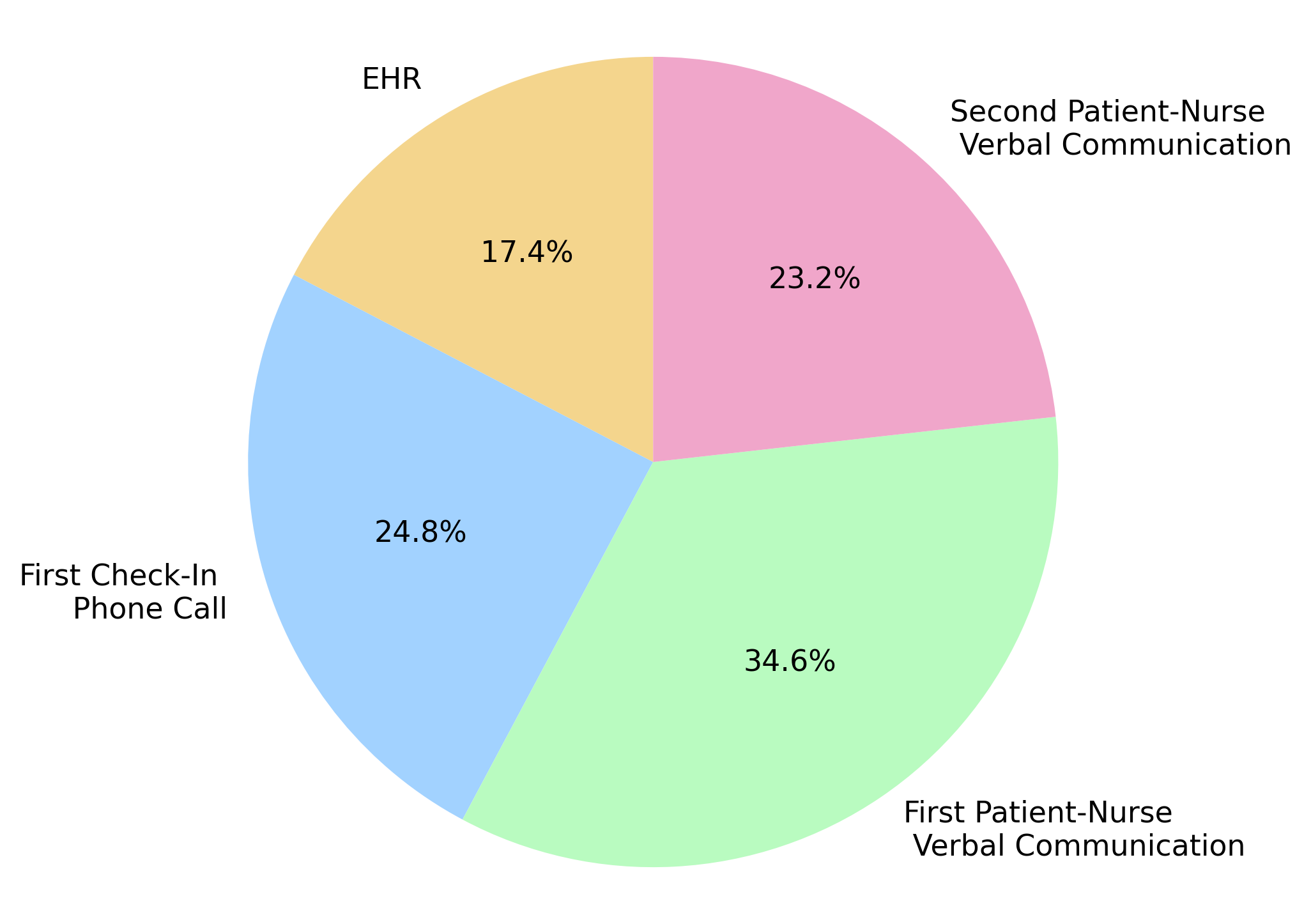}
        \caption{Modality-level Contribution}
        \label{fig:attr_a}
    \end{subfigure}\hfill
    \begin{subfigure}[t]{0.48\columnwidth}
        \centering
        \includegraphics[width=\linewidth]{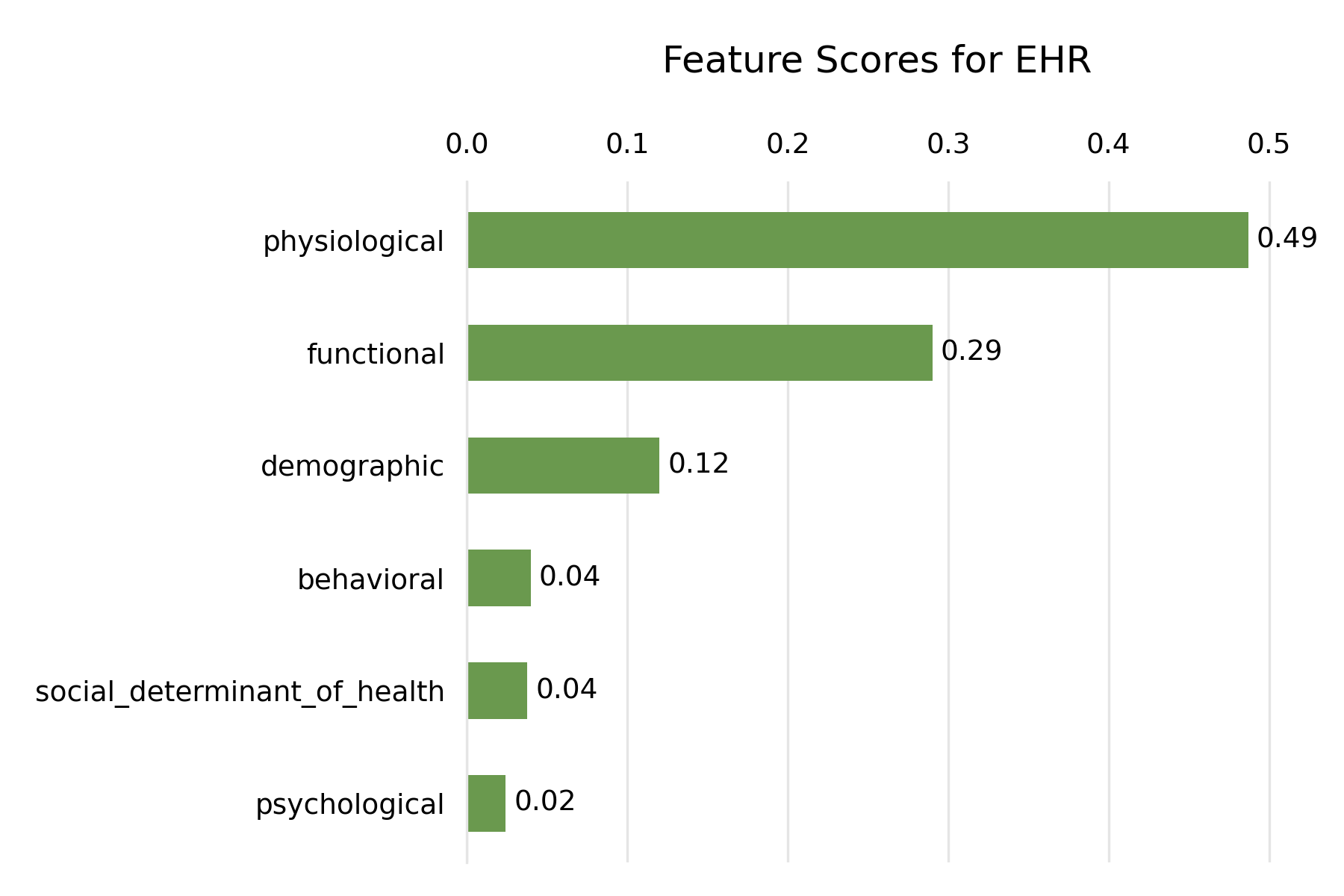}
        \caption{Structured EHR Features}
        \label{fig:attr_b}
    \end{subfigure}

    \begin{subfigure}[t]{0.48\columnwidth}
        \centering
        \includegraphics[width=\linewidth]{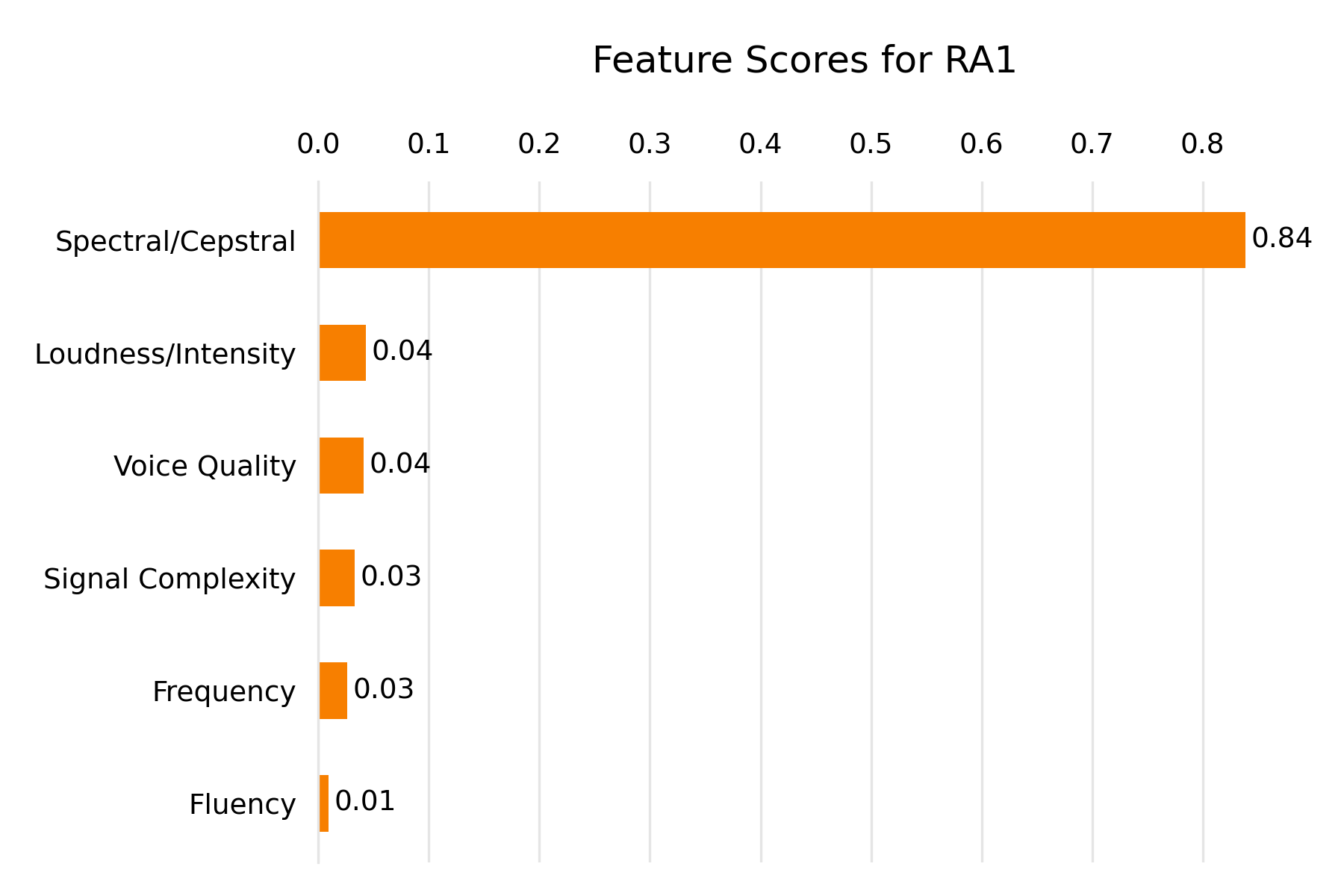}
        \caption{Phone Call Features}
        \label{fig:attr_c}
    \end{subfigure}\hfill
    \begin{subfigure}[t]{0.48\columnwidth}
        \centering
        \includegraphics[width=\linewidth]{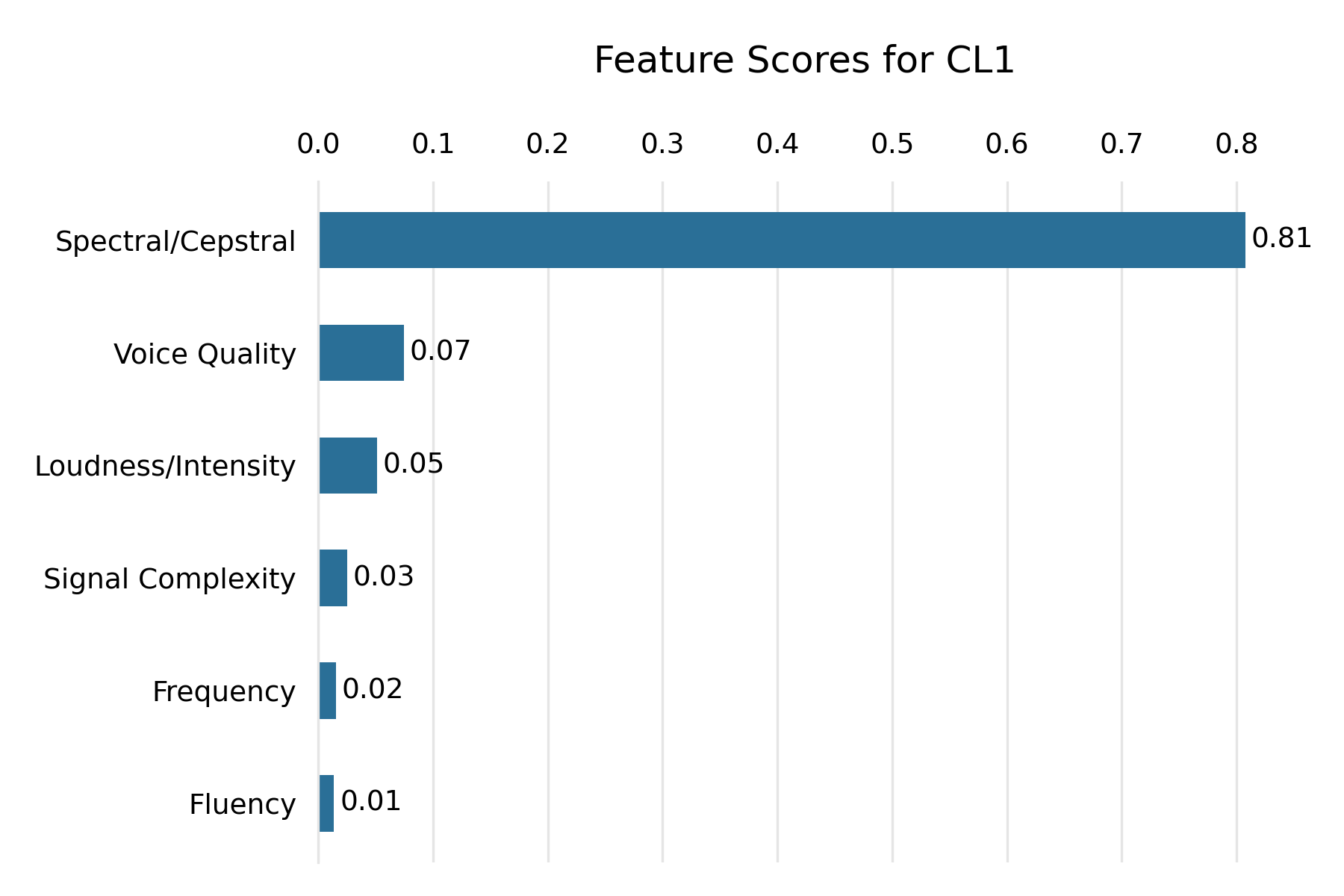}
        \caption{Verbal Communication Features}
        \label{fig:attr_d}
    \end{subfigure}

    \caption{Gradient$\times$Input attribution result. 
    (a) Modality-level contributions of EHR, first check-in phone call, and both patient-nurse verbal communications; 
    (b) dominant EHR feature groups; 
    and (c-d) speech feature groups from check-in phone calls and patient-nurse verbal communication.}
    
    \label{fig:gradient_input}
\end{figure}

Gradient$\times$Input attribution analysis revealed clear differences across input sources (Figure \ref{fig:attr_a}). The first patient-nurse verbal communication contributed the largest share (34.6\%), followed by the first check-in phone call (24.8\%) and the second patient-nurse verbal communication (23.2\%). EHR variables accounted for the smallest portion (17.4\%). This finding indicates that naturalistic patient-nurse verbal communication provide the strongest predictive cues, while EHR data adds complementary but weaker contributions.

Within EHR features (Figure \ref{fig:attr_b}), physiological and functional variables dominated, explaining nearly 80\% of the contribution mass. Demographic, behavioral, and social determinants had a modest impact, while psychological indicators contributed minimally.

When comparing acoustic versus linguistic modalities, contributions were nearly balanced (linguistic: 47.40\%, acoustic: 52.60\%). Within the acoustic modality (Figure \ref{fig:attr_c} and Figure \ref{fig:attr_d}), spectral and cepstral features accounted for more than 80\% of the attribution mass across both check-in calls and patient-nurse verbal communications, reflecting sensitivity to articulatory imprecision, monotonic prosody, and reduced clarity, characteristics consistently identified as markers of cognitive impairment \cite{Themistocleous2020, Martnez-Nicols2021, Niemel2025}. Voice quality and loudness or intensity contributed at secondary levels, reflecting the impact of neuromuscular changes on vocal stability and amplitude control \cite{Parlak2023, Mahon2022}. In contrast, frequency cues, fluency, and signal complexity contributed only marginally.

Taken together, the explainability analysis shows that the model relies heavily on low-level acoustic biomarkers from speech and core physiological/functional data from EHR, while other categories provide complementary but weaker contributions. This reinforces the value of routine conversational speech as a sensitive, non-invasive marker of cognitive decline.

\subsection{Robustness and ablation analyses}

To assess the impact of missing data imputation, we conducted a 
sensitivity analysis restricted to the 113 participants with complete 
data across all modalities. This subset achieved F1 = 81.85 $\pm$ 3.39, 
comparable to the full-dataset result (F1 = 83.08 $\pm$ 3.59), 
confirming that mean imputation did not meaningfully inflate performance.

To isolate the relative contribution of acoustic versus linguistic 
information within the speech modalities, we trained single-modality 
variants of the model. Acoustic features alone achieved F1 = 79.61 $\pm$ 
3.48 and linguistic features alone achieved F1 = 76.21 $\pm$ 3.80, 
both below the combined speech representation (F1 = 83.08 $\pm$ 3.59). 
This performance gap confirms that acoustic and linguistic streams carry 
complementary information, consistent with the near-balanced attribution 
scores reported in Section~\ref{sec:contributions} (acoustic: 52.60\%, 
linguistic: 47.40\%), and justifies the multimodal fusion design.

Performance was additionally stable across gender (female: F1 = 81.29 
$\pm$ 4.53; male: F1 = 85.74 $\pm$ 5.30) and older age groups (50-74: 
F1 = 79.02 $\pm$ 6.13; 75-99: F1 = 84.00 $\pm$ 8.94), suggesting the model does not disproportionately rely on demographic proxies.

\section{Discussion and conclusion}

This study demonstrates that natural speech from check-in phone calls and patient-nurse verbal communications enhances cognitive impairment detection in real-world clinical care. EHR data alone yielded modest results, but adding the first check-in phone call increased discrimination (AUC = 0.76, F1 = 61.95), and incorporating patient-nurse verbal communications raised performance further (AUC = 0.90, F1 = 78.22). The strongest configuration, EHR with the first check-in phone call and both patient-nurse verbal communications, achieved an AUC of 0.92 and F1 of 83.08, reflecting the complementary value of structured records and conversational speech. These findings highlight the potential of natural speech as a non-invasive, scalable biomarker of cognitive decline in real-world clinical care.

These findings also position speech analysis alongside emerging biomarker advances. While FDA-approved plasma assays (e.g., pTau217/$\beta$-amyloid) capture pathology, they do not reflect functional impact. Speech instead provides a functional marker, quantifying real-world communication changes such as reduced pitch range, prosodic flattening, and semantic drift. Combining speech with blood tests enables earlier detection and personalized interventions.

Future work will focus on expanding the dataset to improve generalizability, with special attention to diverse linguistic populations, such as Spanish speakers. Larger longitudinal studies are needed to test whether the identified speech features predict progressive decline rather than short-term fluctuations.

\section{AI disclosure}
We used ChatGPT (OpenAI, GPT-5) to assist proofreading the manuscript for language quality. The content generated by this tool was thoroughly reviewed, revised, and approved by the authors. No AI tools were used for drafting the manuscript, data analysis, experiment design, or results interpretation.

\bibliographystyle{IEEEtran}
\bibliography{mybib}

\end{document}